\documentclass[conference]{IEEEtran}
\usepackage[T1]{fontenc}
\usepackage[utf8]{inputenc}
\usepackage{amsmath,graphicx,booktabs,multirow,xcolor,microtype,tikz,enumitem,cite}
\usepackage{etoolbox}
\usepackage[most]{tcolorbox}
\usepackage[font=footnotesize]{caption}
\usepackage[hidelinks]{hyperref}
\usetikzlibrary{arrows.meta,positioning,calc}
\definecolor{wgblue}{HTML}{257DE0}\definecolor{wgorange}{HTML}{F47230}\definecolor{wggreen}{HTML}{00B894}\definecolor{wggray}{HTML}{8A8A8A}
\newcommand{\method}{WAM-Guard}
\newcommand{\takeaway}[1]{\smallskip\noindent\textbf{Takeaway.} \textit{#1}}
\newcommand{\nAurocValue}{0.701}

\newcommand{\nDetValue}{30\%}

\newcommand{\nAurocRise}{0.725}

\newcommand{\nDetRise}{39\%}

\newcommand{\nAurocEffRise}{0.729}
\newcommand{\nAurocImag}{0.682}

\newcommand{\nDetImag}{37\%}

\newcommand{\nAurocProbe}{0.658}

\newcommand{\nDetProbe}{59\%}

\newcommand{\nFAProbe}{32\%}

\newcommand{\nAurocGuard}{0.795}

\newcommand{\nDetGuard}{50\%}
\newcommand{\nMatGuard}{51\%}
\newcommand{\nFAGuard}{11\%}

\newcommand{\nAurocEffGuard}{0.791}
\newcommand{\nBestSingle}{37\%}
\newcommand{\nBestSingleName}{value rise}

\newcommand{\nGainMin}{0.07}
\newcommand{\nGainMax}{0.14}

\newcommand{\nNSettings}{7}
\newcommand{\nTq}{16}
\newcommand{\nFitS}{33}
\newcommand{\nFitF}{37}
\newcommand{\nOnlyOneFail}{36\%}
\newcommand{\nTwoPlusFail}{36\%}
\newcommand{\nTwoPlusSucc}{3\%}
\newcommand{\nAnyAlarmSucc}{33\%}
\newcommand{\nGuardAlarmSucc}{7\%}
\newcommand{\nDIndep}{1.41}
\newcommand{\nDObs}{1.28}
\newcommand{\nDIndepEff}{1.18}
\newcommand{\nDObsEff}{1.20}
\newcommand{\nMaxCorr}{0.30}
\newcommand{\nAblAll}{0.829}
\newcommand{\nAblNoRise}{0.752}
\newcommand{\nAblNoImag}{0.811}
\newcommand{\nAblNoProbe}{0.813}

\newcommand{\nEarlyQ}{8}

\newcommand{\nAllAurocRise}{0.740}

\newcommand{\nAllMatGuard}{61\%}
\newcommand{\nAllAurocGuard}{0.827}

\newcommand{\nAllRiseMat}{+20 [+5, +27]}

\newcommand{\nRiseMat}{+14 [-3, +24]}
\newcommand{\nAllRiseGainEff}{+0.085 [+0.034, +0.136]}

\newcommand{\nRiseGainEff}{+0.062 [-0.008, +0.141]}

\newcommand{\nAllBest}{41\%}

\newcommand{\nEarlyVsRise}{+0.040 [-0.012, +0.092]}
\newcommand{\nMidQ}{12}
\newcommand{\nMidVsRise}{+0.031 [-0.024, +0.091]}
\newcommand{\nOverMin}{28\%}
\newcommand{\nOverMax}{49\%}
\newcommand{\nPredHeld}{5}

\newtcolorbox{summarybox}{colback=wgblue!5,colframe=wgblue!70,boxrule=.6pt,arc=2pt,left=5pt,right=5pt,top=4pt,bottom=4pt,fontupper=\small}
\setlist{nosep,leftmargin=*}

\title{\method{}: Three Weak Signals Make a Stronger\\ Failure Monitor for World Action Models}
\author{\IEEEauthorblockN{Tsung-Lung Yang}\IEEEauthorblockA{National University, San Diego, CA, USA\\ webureetaipei@gmail.com}}

\newsavebox{\overviewbox}
\makeatletter\apptocmd{\@maketitle}{\begin{center}\usebox{\overviewbox}\end{center}\vspace{-1mm}\noindent\begin{minipage}{\textwidth}\setcounter{figure}{0}\captionof{figure}{\overviewcaption}\end{minipage}\vspace{4mm}\par}{}{\errmessage{title patch failed}}\makeatother
\newcommand{\overviewcaption}{\textbf{\method{} in one picture.} While a world action model controls the robot, it also produces a value (how well the task is going), an imagined next view, and internal features. \method{} turns them into three warning signs, averages them, and raises an alarm when the average is high. No extra pass through the model is needed.}
\begin{document}
\begin{lrbox}{\overviewbox}\footnotesize
\begin{tikzpicture}[font=\footnotesize,>={Stealth[length=5pt]},
 box/.style={draw=black!45,rounded corners=2pt,align=center,inner sep=4pt,fill=white},
 sig/.style={box,minimum width=39mm,minimum height=9.5mm},
 hd/.style={font=\footnotesize\bfseries,text=black!75}]
\node[box,minimum height=15mm,minimum width=20mm] (cam) {camera views\\+ instruction};
\node[box,fill=black!6,minimum height=33mm,minimum width=26mm,right=7mm of cam] (wam) {\textbf{World action}\\\textbf{model}\\[2pt]\scriptsize plans 16 actions\\\scriptsize per query};
\node[sig,draw=wgorange,fill=wgorange!9,right=17mm of wam] (i) {\textbf{Imagined change}\\\scriptsize ``Will anything move?''};
\node[sig,draw=wggray,fill=wggray!12,above=2.5mm of i] (v) {\textbf{Value rise}\\\scriptsize ``Am I getting closer?''};
\node[sig,draw=wggreen,fill=wggreen!10,below=2.5mm of i] (p) {\textbf{Feature probe}\\\scriptsize ``Does this look like past failures?''};
\node[box,draw=wgblue,fill=wgblue!9,minimum height=20mm,minimum width=26mm,right=11mm of i] (avg) {\textbf{\method{}}\\[2pt]\scriptsize same scale,\\\scriptsize then average};
\node[box,right=9mm of avg,minimum width=22mm,minimum height=9mm,yshift=7mm] (ok) {low: keep going};
\node[box,draw=red!70,fill=red!7,right=9mm of avg,minimum width=22mm,minimum height=9mm,yshift=-7mm] (al) {\textbf{high: alarm}};
\draw[->] (cam)--(wam);
\draw[->] (wam.east|-v)--node[above,font=\scriptsize]{value}(v.west);
\draw[->] (wam.east|-i)--node[above,font=\scriptsize]{next view}(i.west);
\draw[->] (wam.east|-p)--node[above,font=\scriptsize]{features}(p.west);
\draw[->] (v.east)--($(avg.west)+(0,6mm)$);\draw[->] (i.east)--(avg.west);\draw[->] (p.east)--($(avg.west)+(0,-6mm)$);
\draw[->] (avg.east|-ok)--(ok);\draw[->] (avg.east|-al)--(al);
\node[hd,above=2.2mm of v] {1. Read three signals};
\node[hd] at (avg|-{$(v.north)+(0,4.2mm)$}) {2. Combine};
\node[hd] at (ok|-{$(v.north)+(0,4.2mm)$}) {3. Decide};
\end{tikzpicture}
\end{lrbox}
\maketitle\setcounter{figure}{1}
\makeatletter\def\@currentlabel{1}\label{fig:overview}\makeatother

\begin{abstract}
A robot that acts on its own should notice when it is about to fail. World action models are a new kind of robot policy that, along with each action, also imagines what the robot will see next and estimates how well the task is going. We ask whether these by-products can warn us of failure. Each one alone is a weak warning sign. \method{} reads three of them (how much the estimated progress rises, how much change the model imagines, and what its internal features look like), puts them on one scale, and averages them. We froze this design and then tested it in closed loop on new starting states, with Cosmos Policy on ten long manipulation tasks and in seven settings, including faster and compressed versions of the policy. \method{} separates failures from successes better than every one of its signals (average AUROC \nAurocGuard{} against \nAurocRise{} for the best one). At 10\% false alarms it catches \nMatGuard{} of failures on average, against \nBestSingle{}; this second gap is certain only in a larger secondary sample. The reason is simple: the signals make nearly unrelated mistakes, and which one is best changes from test to test, so an average is the safer choice. We also report practical lessons for testing robot policies, among them that changing nothing but the random noise flips the outcome of one episode in eight.
\end{abstract}

\section{Introduction}

Robots fail: they miss a grasp, drop an object, or stall. A \emph{failure monitor} watches the robot while it works and raises an alarm early enough for a person or a backup controller to step in. A useful monitor has to do two things at once: catch many failures and rarely interrupt a robot that is doing fine.

\emph{World action models} (WAMs) offer a new opportunity~\cite{wamsurvey}. A WAM such as Cosmos Policy~\cite{cosmospolicy} does more than output actions. In the same computation it imagines the next camera view and estimates a \emph{value}, a score for how well the task is going. So the model already produces material for judging itself. But can we trust it? Recent studies are cautious: world models tend to imagine success even when the robot fails~\cite{dream}, and the value of Cosmos Policy says little about which candidate action is best~\cite{headroom}. In our tests, too, the value alone is a weak monitor.

\textbf{Our idea} is not to look for one perfect signal, but to combine several weak ones that fail in different ways (Fig.~\ref{fig:overview}). This is how a careful person judges: progress has stopped, nothing seems about to move, and the scene looks like earlier failures. Any one of these can be a coincidence. Together they are a warning.

\textbf{Why efficiency matters.} WAMs are slow, so in practice they are run with shortcuts such as fewer denoising steps or caching. Recent work on other robot policies shows that such changes can silently break a monitor that was tuned before the change~\cite{yeung,bysani}. A monitor for WAMs therefore has to be tested with these shortcuts switched on.

\begin{summarybox}
\textbf{The paper in one minute}
\begin{itemize}
\item \textbf{Problem.} Every failure signal inside a world action model is weak on its own, and nobody knows in advance which one will work best.
\item \textbf{Method.} Put three signals on one scale and average them. That is all.
\item \textbf{Main result.} Better than \emph{every} single signal on new starting states: AUROC \textbf{\nAurocGuard{}} against \nAurocRise{} for the best one.
\item \textbf{In practice.} At the same 10\% false alarms it catches \textbf{\nMatGuard{}} of failures on average; the best single signal catches \nBestSingle{} (less certain, see Sec.~\ref{sec:results}).
\item \textbf{Why it works.} The signals make nearly unrelated mistakes, so real failures add up and false alarms cancel out.
\end{itemize}
\end{summarybox}

\noindent\textbf{Contributions.}
\begin{enumerate}
\item \textbf{A simple combined monitor for world action models} that uses only what the policy already computes (Sec.~\ref{sec:method}).
\item \textbf{A closed-loop test under cheaper inference and degraded input}, against every one of its single signals (Sec.~\ref{sec:results}).
\item \textbf{An explanation of why combining helps}, with predictions written down before the confirmation runs were analyzed (Sec.~\ref{sec:why}).
\item \textbf{Practical lessons} for anyone who tests robot policies or monitors (Sec.~\ref{sec:lessons}).
\end{enumerate}

\begin{table*}[t]
\centering\small
\caption{\textbf{Results at a glance.} The first three rows are about \method{}; the others are useful for anyone who tests or speeds up robot policies.}
\label{tab:glance}
\renewcommand{\arraystretch}{1.25}
\begin{tabular}{@{}r@{\hspace{10pt}}p{.44\textwidth}p{.31\textwidth}@{}}
\toprule
\multicolumn{1}{c}{Number} & What it says & Why it matters\\
\midrule
{\large\textbf{\textcolor{wgblue}{\nAurocGuard{} vs.\ \nAurocRise{}}}} & AUROC of \method{} and of the best single signal; the lead over all four signals is clear (Table~\ref{tab:diff}) & A better monitor without a new model\\
{\large\textbf{\textcolor{wgblue}{\nMatGuard{} vs.\ \nBestSingle{}}}} & Failures caught at 10\% false alarms, \method{} and the best single signal (Fig.~\ref{fig:main}) & About a third more failures caught\\
{\large\textbf{\textcolor{wgblue}{\nFAGuard{} vs.\ \nFAProbe{}}}} & False alarms of \method{} and of a standard feature probe when alarm levels are set once and kept (Fig.~\ref{fig:operating}) & Far fewer needless stops\\
\midrule
{\large\textbf{1 in 8}} & Episodes that change between success and failure when only the random noise changes (Fig.~\ref{fig:lessons}b) & Small success gaps can be pure noise\\
{\large\textbf{$-$36\%}} & Time per query with one denoising step instead of five (Fig.~\ref{fig:lessons}d) & More time saved than by our caching ($-13\%$)\\
{\large\textbf{11 of 29}} & First images that changed because the simulator had been used before (Sec.~\ref{sec:lessons}) & ``Same start'' comparisons may not be the same\\
\bottomrule
\end{tabular}
\end{table*}

\section{A World Action Model Already Gives Warning Signs}
\label{sec:signals}

\textbf{The policy.} We use the public Cosmos Policy checkpoint for the LIBERO benchmark, a video model with two billion parameters that was fine-tuned for robot control~\cite{cosmospolicy}. At each \emph{query} it receives the current camera images and the instruction. Starting from noise, it produces 16 actions, the next view, and a value together in five \emph{denoising steps}. The robot executes all 16 actions and then asks again.

\textbf{Three warning signs.} From each query we read three numbers. All are oriented so that \emph{higher means more likely to fail}.
\begin{itemize}
\item \textbf{Value rise: ``Am I getting closer?''} The value now minus the value at the start. A small rise is a warning.
\item \textbf{Imagined change: ``Will anything move?''} How different the imagined next wrist-camera view is from the current one, averaged over the episode so far. Little change is a warning: a stuck robot expects to stay stuck.
\item \textbf{Feature probe: ``Does this look like past failures?''} A small linear classifier on the model's internal features, trained on 100 labeled episodes of the original policy. This is the standard approach for robot policies~\cite{safe}.
\end{itemize}
The first two are outputs of the model itself. The third needs labeled examples. We also report the raw \emph{value} as a fourth single signal.

\section{\method{}: Put Three Signals on One Scale and Average Them}
\label{sec:method}

\subsection{Combine: one scale, then a plain average}
The three signals have different units, so we first express each one in the same terms: how far is it from its usual level? With $s_k$ the reading of signal $k$, and $\mu_k$ and $\sigma_k$ its mean and standard deviation over calibration episodes of the original policy, the \method{} score is
\begin{equation}
 S=\frac{1}{3}\sum_{k=1}^{3}\frac{s_k-\mu_k}{\sigma_k}.
\end{equation}
There are no weights to learn. In our exploration runs, learned weights did worse than this plain average, probably because labeled failures are few.

\subsection{Decide: one alarm level}
An alarm is raised when $S$ exceeds a level $\tau$. We choose $\tau$ so that about 90\% of successful calibration episodes stay below it, using the standard conformal rule~\cite{conformal}. This needs only successful episodes of the original policy.

\subsection{Check: has a signal drifted?}
When the policy is changed, for example to make it faster, a signal can drift, and an old alarm level no longer means what it did. \method{} looks for this without any success or failure labels. It runs unlabeled episodes before and after the change and compares how often the probe alone would raise an alarm. If this rate moved by at least 7 percentage points, the probe's readings are shifted and rescaled to match their earlier distribution. This is a simpler relative of earlier label-free repairs for probes~\cite{duan,bysani}. The two built-in signals are left untouched.

\takeaway{\method{} is an average of three standardized numbers, one alarm level, and one drift check.}

\section{How We Tested It: Closed-Loop Runs, a Frozen Method, New Starting States}
\label{sec:setup}

\begin{table*}[t]
\centering\footnotesize\setlength{\tabcolsep}{4.5pt}
\caption{\textbf{What we changed about the policy.} Success change is in percentage points relative to the original policy on the same starting states (exploration: 300 episodes per setting; confirmation: 200, with 95\% intervals). Simulated 5-bit weights and shrunken images save no computation in our setup.}
\label{tab:settings}
\begin{tabular}{@{}llcccc@{}}
\toprule
Setting & What we change & \shortstack{less\\compute} & \shortstack{seconds\\per query} & \shortstack{success change,\\exploration} & \shortstack{success change,\\confirmation}\\
\midrule
Original (5 steps) & Original policy, 5 denoising steps & -- & 1.91 & 64.3\% & 61.0\%\\
Original, new noise & nothing but the random sampling noise & no & 1.93 & not run & $-3.0$ {\scriptsize$[-8.0, +2.0]$}\\
\multicolumn{6}{@{}l}{\textit{Efficient inference methods}}\\
1 step & 1 denoising step instead of 5 & yes & 1.23 & $-4.0$ & $-5.5$ {\scriptsize$[-10.5, -1.0]$}\\
3 steps & 3 denoising steps instead of 5 & yes & not measured & $-2.0$ & not run\\
Caching & 21 of 28 blocks reuse earlier results on 2 of 5 steps & yes & 1.67 & $-3.0$ & $-8.0$ {\scriptsize$[-13.0, -3.0]$}\\
5-bit weights & weights rounded to 5 bits (simulated) & no & 1.94 & $-7.0$ & $-12.0$ {\scriptsize$[-18.5, -6.0]$}\\
\multicolumn{6}{@{}l}{\textit{Degraded input}}\\
128 px input & camera images shrunk to 128 px, scaled back up & no & 1.96 & $-1.3$ & $-11.0$ {\scriptsize$[-16.5, -5.5]$}\\
48 px input & camera images shrunk to 48 px, scaled back up & no & 1.95 & $-14.7$ & $-11.5$ {\scriptsize$[-18.5, -4.5]$}\\
\bottomrule
\end{tabular}
\end{table*}

\textbf{Tasks.} We use the ten long tasks of LIBERO~\cite{libero}, a simulated household benchmark. The policy usually succeeds there under normal conditions, which leaves too few failures to study. We therefore move the third-person camera by 16.5\,cm. The original policy then succeeds in 61\% of the confirmation episodes.

\textbf{Settings.} Table~\ref{tab:settings} lists what we change. Fewer steps, caching, and low-precision weights stand for \emph{efficient inference}. Shrunken images stand for \emph{degraded input}: they are scaled back to full size, so they save nothing. In every setting the robot runs in closed loop: a changed action changes what the robot sees next.

\textbf{What we measure.} \emph{Failures caught} is the share of failing episodes that raise an alarm. \emph{False alarms} is the share of successful episodes that raise one. For a fair comparison we set every monitor to the same 10\% false alarms in each setting. We also report AUROC, the chance that a failing episode gets a higher score than a successful one (0.5 is guessing, 1.0 is perfect).

\textbf{Only running episodes count.} We judge at query \nTq{}, the median length of a successful calibration episode, and only for episodes that are still running. Otherwise a monitor gets credit for noticing that a task is already finished (Sec.~\ref{sec:lessons}).

\textbf{Explore first, then confirm.} We chose the signals, the average, and all thresholds on an \emph{exploration} set. We then froze them and ran a \emph{confirmation} set with 200 starting states per setting that had not been used before. Half of them serve the drift check; the \emph{main analysis} uses the other 100, on which nothing is fitted or repaired. A \emph{secondary analysis} uses all 200 for more precision. The main text reports the confirmation set; Appendix~\ref{app:explore} reports the exploration set. Appendix~\ref{app:timeline} states exactly what was fixed when, including the parts we added later. Intervals are 95\% bootstrap intervals that resample whole episodes.

\section{Results: Better Than Every Single Signal}
\label{sec:results}

\begin{figure*}[t]
\centering\includegraphics[width=\textwidth]{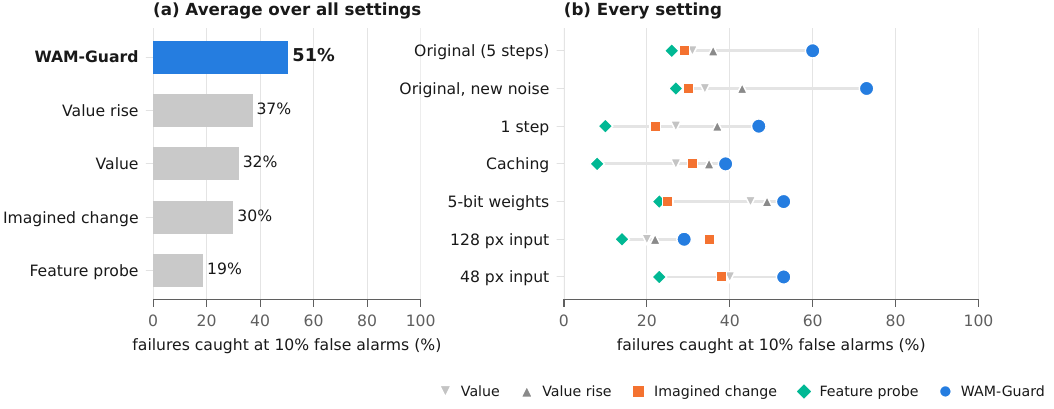}
\caption{\textbf{Failures caught when every monitor is set to 10\% false alarms.} (a) Average over all \nNSettings{} settings. (b) Each setting separately; gray lines connect the weakest single signal with \method{}. Main analysis, 100 new starting states per setting.}
\label{fig:main}
\end{figure*}

\subsection{\method{} beats every single signal}
\textbf{It separates failures from successes better.} The average AUROC is \nAurocGuard{} for \method{}, against \nAurocRise{} for value rise, \nAurocValue{} for the value, \nAurocImag{} for imagined change, and \nAurocProbe{} for the probe. \method{} is the best monitor in each of the \nNSettings{} settings (Table~\ref{tab:main}).

\textbf{The lead is clear against all of them.} We did not pick one convenient opponent. We call \method{} better only if the 95\% interval of the difference is above zero for \emph{every} single signal. It is (Table~\ref{tab:diff}): the gains range from \nGainMin{} to \nGainMax{}. The secondary analysis on all 200 starting states agrees, with \nAllAurocGuard{} for \method{} and \nAllAurocRise{} for the best single signal.

\textbf{It catches more failures.} At 10\% false alarms, \method{} catches \nMatGuard{} of failures on average and the best single signal, \nBestSingleName{}, catches \nBestSingle{} (Fig.~\ref{fig:main}). This second measure is noisier, because the alarm level is set on about 30 successful episodes per setting. In the main analysis the lead over value rise is not certain (\nRiseMat{} points); with all 200 starting states it is (\nAllMatGuard{} against \nAllBest{}, difference \nAllRiseMat{} points).

\takeaway{Averaging three weak signals gives a better monitor than any one of them.}

\begin{table*}[t]
\centering\small
\caption{\textbf{All settings, main analysis.} Best monitor per setting in bold. ``succ./fail.'' counts the evaluated episodes still running at query \nTq{}. Rise: value rise. Imag.: imagined change. Guard: \method{}.}
\label{tab:main}
\begin{tabular}{@{}l@{\hspace{6pt}}r@{\hspace{8pt}}ccccc@{\hspace{10pt}}ccccc@{}}
\toprule
& & \multicolumn{5}{c}{\textbf{AUROC}} & \multicolumn{5}{c@{}}{\textbf{Failures caught at 10\% false alarms (\%)}}\\
\cmidrule(r{10pt}){3-7}\cmidrule{8-12}
Setting & succ./fail. & Value & Rise & Imag. & Probe & \textbf{Guard} & Value & Rise & Imag. & Probe & \textbf{Guard}\\
\midrule
Original (5 steps) & 30/42 & 0.758 & 0.791 & 0.659 & 0.700 & \textbf{0.829} & 31 & 36 & 29 & 26 & \textbf{60}\\
Original, new noise & 30/44 & 0.775 & 0.789 & 0.639 & 0.707 & \textbf{0.841} & 34 & 43 & 30 & 27 & \textbf{73}\\
1 step & 26/49 & 0.673 & 0.703 & 0.651 & 0.669 & \textbf{0.767} & 27 & 37 & 22 & 10 & \textbf{47}\\
Caching & 28/49 & 0.674 & 0.722 & 0.706 & 0.577 & \textbf{0.779} & 27 & 35 & 31 & 8 & \textbf{39}\\
5-bit weights & 32/53 & 0.744 & 0.762 & 0.675 & 0.654 & \textbf{0.827} & 45 & 49 & 25 & 23 & \textbf{53}\\
128 px input & 28/51 & 0.608 & 0.615 & 0.714 & 0.602 & \textbf{0.735} & 20 & 22 & \textbf{35} & 14 & 29\\
48 px input & 34/53 & 0.673 & 0.695 & 0.727 & 0.696 & \textbf{0.789} & 40 & 38 & 38 & 23 & \textbf{53}\\
\midrule
\textit{Average} & & 0.701 & 0.725 & 0.682 & 0.658 & \textbf{0.795} & 32 & 37 & 30 & 19 & \textbf{51}\\
\bottomrule
\end{tabular}
\end{table*}

\begin{table}[t]
\centering\scriptsize\setlength{\tabcolsep}{2.5pt}
\caption{\textbf{Gain over each single signal}, averaged over settings, with 95\% intervals. Main analysis. Failures caught in percentage points.}
\label{tab:diff}
\begin{tabular}{@{}lccc@{}}
\toprule
WAM-Guard minus & AUROC & \shortstack{caught at\\10\% false alarms} & \shortstack{caught at the\\inherited alarm level}\\
\midrule
\multicolumn{4}{@{}l}{\textit{All settings}}\\
\quad Value & $+.095$ {\scriptsize$[+.028, +.167]$} & $+19$ {\scriptsize$[+0, +32]$} & $+21$ {\scriptsize$[+10, +31]$}\\
\quad Value rise & $+.070$ {\scriptsize$[+.013, +.133]$} & $+14$ {\scriptsize$[-3, +24]$} & $+11$ {\scriptsize$[+2, +20]$}\\
\quad Imagined change & $+.114$ {\scriptsize$[+.041, +.194]$} & $+21$ {\scriptsize$[+5, +33]$} & $+14$ {\scriptsize$[+2, +26]$}\\
\quad Feature probe & $+.138$ {\scriptsize$[+.050, +.228]$} & $+32$ {\scriptsize$[+4, +48]$} & $-9$ {\scriptsize$[-20, +3]$}\\
\multicolumn{4}{@{}l}{\textit{Efficient methods only}}\\
\quad Value & $+.094$ {\scriptsize$[+.018, +.182]$} & $+13$ {\scriptsize$[-7, +33]$} & $+22$ {\scriptsize$[+13, +34]$}\\
\quad Value rise & $+.062$ {\scriptsize$[-.008, +.141]$} & $+6$ {\scriptsize$[-12, +24]$} & $+11$ {\scriptsize$[+2, +22]$}\\
\quad Imagined change & $+.114$ {\scriptsize$[+.029, +.208]$} & $+20$ {\scriptsize$[+1, +36]$} & $+14$ {\scriptsize$[+2, +27]$}\\
\quad Feature probe & $+.158$ {\scriptsize$[+.049, +.269]$} & $+32$ {\scriptsize$[+1, +53]$} & $-3$ {\scriptsize$[-17, +11]$}\\
\bottomrule
\end{tabular}
\end{table}

\subsection{The lead remains when the policy runs cheaper}
Over the three efficient inference methods, the average AUROC is \nAurocEffGuard{} for \method{} and \nAurocEffRise{} for the best single signal. The lead is clear against three of the four signals. Against value rise it is about as large as before, but with fewer settings the main analysis cannot settle it (\nRiseGainEff{}); the secondary analysis can (\nAllRiseGainEff{}).

\takeaway{\method{} keeps its average lead with fewer steps, caching, and low-precision weights, without being redesigned.}

\subsection{In use: fewer false alarms than the probe, more failures caught than the rest}
\begin{figure}[t]
\centering\includegraphics[width=\columnwidth]{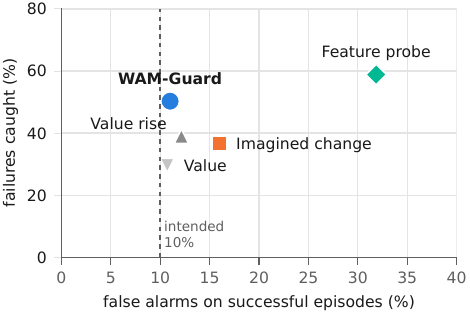}
\caption{\textbf{With the alarm levels one would really use.} Every level was set on the original policy in the exploration runs and then kept. Up and to the left is better.}
\label{fig:operating}
\end{figure}
In practice the alarm level is set once and then kept. Fig.~\ref{fig:operating} shows what happens. \method{} stays close to the intended 10\% false alarms (\nFAGuard{}) and catches \nDetGuard{} of failures, more than value rise (\nDetRise{}), imagined change (\nDetImag{}), and the value (\nDetValue{}). The probe catches somewhat more (\nDetProbe{}), but it interrupts \nFAProbe{} of successful episodes. We had set the stricter goal of catching more failures than \emph{every} single signal at these levels. Because of the probe, that goal was not met.

\subsection{It helps later in a task, not at the start}
\begin{figure}[t]
\centering\includegraphics[width=\columnwidth]{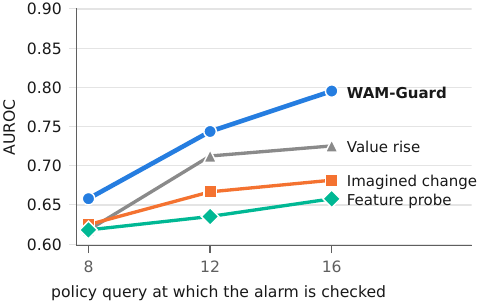}
\caption{\textbf{When does combining help?} Average AUROC over all settings when the alarm is checked at different times. Only episodes still running are counted.}
\label{fig:time}
\end{figure}
Early in an episode there is little to see, and all monitors are close to guessing. \method{} has the highest average at every time we checked (Fig.~\ref{fig:time}), but at query \nEarlyQ{} and query \nMidQ{} its lead over value rise is within the noise (\nEarlyVsRise{} and \nMidVsRise{}). It should not be sold as an \emph{earlier} warning. It is a more reliable one.

\subsection{Repairing a drifted signal beats dropping it}
The drift check flagged the probe in three settings: one step, 128 px, and 48 px. We also tried a variant that simply leaves the probe out when it is flagged. Its AUROC is lower in all three (0.729 against 0.767, 0.714 against 0.735, and 0.768 against 0.789). The differences are small, but they point the same way as in the exploration runs: a drifted signal still carries information.

\section{Why It Works: Unrelated Mistakes, and No Reliable Favorite}
\label{sec:why}

\begin{figure*}[t]
\centering\includegraphics[width=\textwidth]{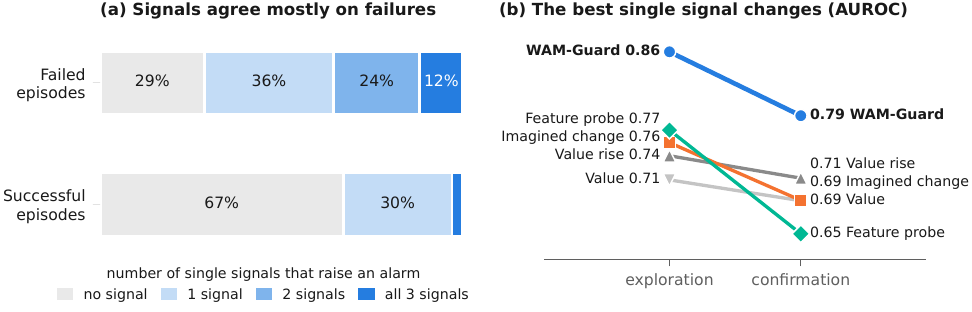}
\caption{\textbf{Why three signals beat one.} (a) Original policy: how many of the three signals raise an alarm, each at its own level. (b) Average AUROC over the six settings that both sets share. The probe goes from best to worst single signal; the average leads both times.}
\label{fig:why}
\end{figure*}

\subsection{The signals make nearly unrelated mistakes}
If three signals were copies of each other, averaging would not help. Ours are close to independent: among successful episodes and among failing ones, the largest correlation between any two is \nMaxCorr{}. For fully independent errors, theory predicts how far the average should move failures away from successes: \nDIndep{} standard deviations. We observe \nDObs{} (efficient methods: \nDIndepEff{} predicted, \nDObsEff{} observed). We had written down before the analysis that the two numbers would agree within 15\%, and they do.

\subsection{Real failures add up, false alarms cancel out}
Fig.~\ref{fig:why}a makes this concrete. At least two signals agree on \nTwoPlusFail{} of failures, but only on \nTwoPlusSucc{} of successes. If we stopped the robot whenever \emph{any} signal raised an alarm, we would interrupt \nAnyAlarmSucc{} of successful episodes. \method{} interrupts \nGuardAlarmSucc{}. At the same time, \nOnlyOneFail{} of failures trigger exactly one signal, so no single signal is enough.

\subsection{The best single signal changes, so do not bet on one}
In the exploration runs, the probe was the best single signal and value rise only third. On new starting states the order turned around: value rise came first and the probe last (Fig.~\ref{fig:why}b). Leaving out a signal tells the same story. Without value rise, AUROC on the original policy now falls from \nAblAll{} to \nAblNoRise{}, more than without imagined change (\nAblNoImag{}) or without the probe (\nAblNoProbe{}); in the exploration runs, value rise had mattered least. Someone who had picked the winner of the first test would have been left with the weakest signal in the second. The average was best both times. We noticed this pattern after the fact, so it needs a test of its own.

\subsection{Different specialties: only partly confirmed}
We had expected imagined change to be better at drops and collisions, and the probe at failed grasps, stalls, and bad placements. The first half held for the efficient methods; the second did not. Unrelated mistakes explain the gain; a neat division of labor does not.

\takeaway{Averaging works because the mistakes are unrelated, and it spares you from guessing which signal to trust.}

\section{Five Lessons for Anyone Testing Robot Policies}
\label{sec:lessons}

\begin{figure*}[t]
\centering\includegraphics[width=\textwidth]{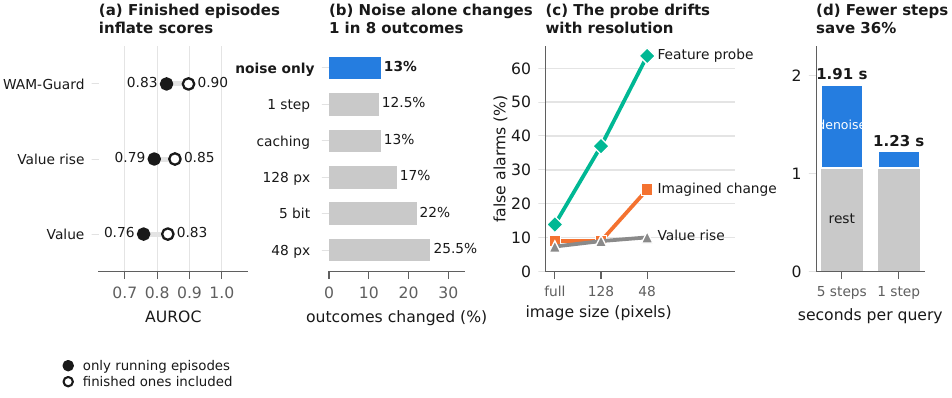}
\caption{\textbf{Practical lessons from the confirmation runs.} (a) AUROC on the original policy, with and without finished episodes. (b) Share of 200 episodes whose outcome differs from the original policy on the same starting state. (c) False alarms at the inherited alarm level when images are shrunk and scaled back (first registered analysis, all 200 episodes). (d) Time per query, split into denoising and everything else (estimated from two timings).}
\label{fig:lessons}
\end{figure*}

These findings came up along the way. They apply to other robot policies and monitors too (Fig.~\ref{fig:lessons}).

\subsection{Always include a noise-only comparison}
We ran the original policy twice on the same 200 starting states and changed nothing but the random sampling noise. The outcome flipped in 13\% of episodes, and success moved by 3 points (Fig.~\ref{fig:lessons}b). One-step inference flips the same share (12.5\%). Its success is 5.5 points lower, and it was also lower in the exploration runs, but how much of that is noise we cannot tell. Without the noise-only run, we would have reported the whole gap as the price of speed.

\subsection{Score only episodes that are still running}
Failing episodes run until the time limit, while successful ones stop early. A monitor read at a fixed time therefore sees many successes at the moment of completion, where success is obvious. In our runs, \nOverMin{} to \nOverMax{} of successful episodes were already over at the time of the check. Counting them raised the AUROC of the value from 0.76 to 0.83 and that of \method{} from 0.83 to 0.90 (Fig.~\ref{fig:lessons}a). Two recent studies describe the same trap for other policies~\cite{egooddball,bysani}. It affected our own first analysis, and we changed the evaluation because of it.

\subsection{Create a new simulator for every episode}
Paired comparisons assume that both policies start from the same scene. In our tests, running other episodes first changed the first camera image in 11 of 29 checks, in 5 of 10 tasks. Setting the random seed again did not fully fix it (9 of 29). Creating a new simulator did (0 of 29), for about 2 seconds per episode.

\subsection{The model's own value keeps its alarm level; a trained probe may not}
We had predicted that the value would keep its false-alarm rate after every change, and it did: in all five changed settings, the rate for value and value rise moved by less than 3 points. The probe's went from 14\% to 37\% with 128 px images and to 64\% with 48 px (Fig.~\ref{fig:lessons}c). A stable alarm rate is not the whole story, though: with 128 px images the value also caught fewer failures (32\% instead of 46\%).

\subsection{Fewer steps save more time than our caching, until everything else dominates}
One denoising step instead of five cuts the time per query from 1.91 to 1.23 seconds ($-36\%$). Our simple caching saves 13\%, and its average success is no better (Table~\ref{tab:settings}). With one step, about 1.06 of 1.23 seconds are spent outside denoising (Fig.~\ref{fig:lessons}d). From there on, better samplers bring little on this hardware: everything around the denoising has become the bottleneck.

\section{Related Work: What Is New Here}
\label{sec:related}

\begin{table}[t]
\centering\scriptsize\setlength{\tabcolsep}{3pt}
\caption{\textbf{Closest work.} A dash means we found no such test in the paper. WAM: world action model. VLA: vision-language-action policy. Other: other generative policies.}
\label{tab:related}
\begin{tabular}{@{}llp{.31\columnwidth}p{.27\columnwidth}@{}}
\toprule
 & Policy & What the monitor reads & Tested after making the policy cheaper\\
\midrule
SAFE~\cite{safe} & VLA & internal features & --\\
FIPER~\cite{fiper} & other & unfamiliar scenes, action uncertainty & --\\
VLA-FAIL~\cite{vlafail} & VLA & features, action consistency & --\\
WAtcher~\cite{watcher} & WAM & views, actions, imagined views & --\\
Ruan et al.~\cite{compatible} & WAM & imagined vs.\ real outcome & --\\
Yeung~\cite{yeung} & VLA & four monitors, one at a time & fewer steps, low precision\\
Bysani~\cite{bysani} & VLA & internal features & low precision (replayed)\\
\textbf{\method{}} & WAM & \textbf{value, imagined change, and features, averaged} & \textbf{fewer steps, caching, low precision}\\
\bottomrule
\end{tabular}
\end{table}

\textbf{Failure monitors for robot policies.} Many monitors read a policy's internal features~\cite{safe,safecast} or check whether its action plans are consistent~\cite{sentinel,vlafail}. Combining monitors is not new in itself: Sentinel pairs detectors for two kinds of failure~\cite{sentinel}, FIPER raises an alarm when the scene looks unfamiliar \emph{and} the planned actions are uncertain~\cite{fiper}, and VLA-FAIL combines a feature-distance score with an action-consistency score~\cite{vlafail}. We combine signals that only a world action model offers.

\textbf{Self-assessment in world models.} FARM and Foresight train failure detectors on world-model features~\cite{farm,foresight}. WAtcher checks each candidate action by imagining its outcome and scoring it with a trained safety head~\cite{watcher}. Li et al.\ train a token that predicts success from a WAM's features~\cite{jil}. Ruan et al.\ show that agreement between imagined and real observations separates success from failure in Cosmos Policy, and that imagined scenes with little motion can look deceptively consistent~\cite{compatible}. This fits our finding that \emph{little imagined change} is itself a warning.

\textbf{Monitors after a policy is changed.} Yeung shows that using fewer steps can switch off an action-consistency monitor completely~\cite{yeung}. Bysani shows that simulated 4-bit weights shift a probe's scores past its threshold and repairs this without labels~\cite{bysani}, following work on language models~\cite{duan}. CARE certifies whether a faster policy still succeeds~\cite{care}. That monitors drift is therefore known, and we do not claim it as our finding. We start from it and ask the next question: \emph{how can a monitor stay useful anyway?} Our answer is to combine signals that do not fail together. We also test it in closed loop on a world action model, with caching, which these studies did not cover.

\textbf{Efficient inference.} Fewer steps~\cite{diagnose} and caching~\cite{bac,c3ache} are common ways to speed up such policies. We use simple versions of them as test conditions and do not claim a new speed-up.

To our knowledge, no earlier work combines a world action model's value, imagination, and features into one failure monitor, or tests such a monitor under cheaper inference.

\section{Limitations: One Policy, One Task Suite, Simulation}
\label{sec:limits}
\begin{itemize}
\item \textbf{One policy, one task suite, simulation only.} A second suite is running at the time of writing. We have no real-robot results.
\item \textbf{One kind of difficulty.} Failures come mainly from a moved camera. Other causes may favor other signals.
\item \textbf{The drift check misses changes.} It only sees how often an alarm is raised. Over all signals we recorded, it missed 6 of 14 cells in which a monitor's behavior had changed, mostly signals that caught fewer failures at an unchanged alarm rate. It also needs unlabeled runs of the changed policy.
\item \textbf{Small samples.} The main analysis has 72 to 87 running episodes per setting. All monitors, ours included, scored lower than in the exploration runs.
\item \textbf{No published monitor as a baseline yet.} We compare with single signals, one of which is a SAFE-style probe, not with complete published systems.
\item \textbf{Quantization is simulated,} and caching is our own simple version.
\item \textbf{Alarms are not acted on.} We measure whether failures are noticed, not whether stopping the robot prevents harm.
\end{itemize}

\section{Conclusion}
World action models already produce several hints that they are about to fail. Each hint is weak, their mistakes are nearly unrelated, and the best one changes from test to test. Averaging them gives a monitor that separates failure from success better than any single hint, on starting states it had never seen. The recipe is short enough to try on any policy that offers more than one signal: put them on one scale, average them, and check for drift whenever the policy changes.

\section*{Acknowledgment}
An AI assistant (Claude, Anthropic) was used to write analysis code, to search and summarize related work, and to draft the text of this paper. The author takes full responsibility for the content.

\bibliographystyle{IEEEtran}
\bibliography{refs}

\begin{thebibliography}{10}
\providecommand{\url}[1]{#1}
\csname url@samestyle\endcsname
\providecommand{\newblock}{\relax}
\providecommand{\bibinfo}[2]{#2}
\providecommand{\BIBentrySTDinterwordspacing}{\spaceskip=0pt\relax}
\providecommand{\BIBentryALTinterwordstretchfactor}{4}
\providecommand{\BIBentryALTinterwordspacing}{\spaceskip=\fontdimen2\font plus
\BIBentryALTinterwordstretchfactor\fontdimen3\font minus
  \fontdimen4\font\relax}
\providecommand{\BIBforeignlanguage}[2]{{%
\expandafter\ifx\csname l@#1\endcsname\relax
\typeout{** WARNING: IEEEtran.bst: No hyphenation pattern has been}%
\typeout{** loaded for the language `#1'. Using the pattern for}%
\typeout{** the default language instead.}%
\else
\language=\csname l@#1\endcsname
\fi
#2}}
\providecommand{\BIBdecl}{\relax}
\BIBdecl

\bibitem{wamsurvey}
Z.~Lu, H.~Zhai, G.~Wang, H.~Zeng, J.~Yang, J.~Liu \emph{et~al.}, ``World-action
  models for robot learning and control: A survey,'' \emph{arXiv preprint
  arXiv:2609.16074}, 2026.

\bibitem{cosmospolicy}
M.~J. Kim, Y.~Gao, T.-Y. Lin, Y.-C. Lin, Y.~Ge, G.~Lam, P.~Liang, S.~Song,
  M.-Y. Liu, C.~Finn, and J.~Gu, ``Cosmos policy: Fine-tuning video models for
  visuomotor control and planning,'' \emph{arXiv preprint arXiv:2601.16163},
  2026.

\bibitem{dream}
J.~Xu, X.~Hu, M.~Chen, P.~Gao, Y.~Ye, and Y.~Shi, ``World models dream of
  success: Diagnosing and repairing failure insensitivity in robot world
  models,'' \emph{arXiv preprint arXiv:2610.09134}, 2026.

\bibitem{headroom}
H.~Gao, Y.~Cao, Y.~Liu, H.~Que, M.~Liu, G.~Guo, Z.~Zou, B.~Chen, and X.~Wang,
  ``Selectable headroom: How much best-of-{N} can gain in world action models
  and where to find it,'' \emph{arXiv preprint arXiv:2610.37196}, 2026.

\bibitem{yeung}
A.~Yeung, ``Does a robot's failure monitor still work after a speed-up?'' in
  \emph{CoRL 2026 Workshop on Efficient Foundation Models for Real-Time
  Embodied AI}, 2026.

\bibitem{bysani}
A.~Bysani, ``Rank-preserving, threshold-breaking: Post-training silently
  decalibrates inherited safety monitors in {VLA} policies,'' in \emph{NeurIPS
  2026 Workshop on Post-Training Adaptation of Robot Foundation Models
  (RoboPAD)}, 2026.

\bibitem{safe}
Q.~Gu, Y.~Ju, S.~Sun, I.~Gilitschenski, H.~Nishimura, M.~Itkina, and
  F.~Shkurti, ``{SAFE}: Multitask failure detection for vision-language-action
  models,'' in \emph{Advances in Neural Information Processing Systems}, 2025.

\bibitem{conformal}
A.~N. Angelopoulos and S.~Bates, ``A gentle introduction to conformal
  prediction and distribution-free uncertainty quantification,'' \emph{arXiv
  preprint arXiv:2107.07511}, 2021.

\bibitem{duan}
E.~Duan, ``Do activation monitors survive model updates? {B}enchmarking,
  predicting, and repairing activation-monitor staleness,'' \emph{arXiv
  preprint arXiv:2606.15980}, 2026.

\bibitem{libero}
B.~Liu, Y.~Zhu, C.~Gao, Y.~Feng, Q.~Liu, Y.~Zhu, and P.~Stone, ``{LIBERO}:
  Benchmarking knowledge transfer for lifelong robot learning,'' in
  \emph{Advances in Neural Information Processing Systems, Datasets and
  Benchmarks Track}, 2023.

\bibitem{egooddball}
Z.~Li, T.~Fan, A.~Wang, and X.~Chen, ``{EgoOddball}: Watching or waiting?
  {A}uditing early warning in robot failure detection,'' \emph{arXiv preprint
  arXiv:2611.38981}, 2026.

\bibitem{fiper}
R.~R{\"o}mer, A.~Kobras, L.~Worbis, and A.~P. Schoellig, ``Failure prediction
  at runtime for generative robot policies,'' in \emph{Advances in Neural
  Information Processing Systems}, 2025.

\bibitem{vlafail}
F.~Seligmann, E.~Gospodinov, E.~U. Dincer, and G.~Neumann, ``{VLA-FAIL}:
  Efficient task failure detection for finetuned vision-language-action
  models,'' \emph{arXiv preprint arXiv:2606.21386}, 2026.

\bibitem{watcher}
Z.~Shan, X.~Ma, K.~Yu, C.~Wang, G.~Wu, Z.~Yang, C.~Zhang, Q.~Li, Y.~Zhang,
  D.~Wang, and Z.~Wang, ``{WAtcher}: Watching ahead for safe robotic
  manipulation with efficient world-action models,'' \emph{arXiv preprint
  arXiv:2611.34124}, 2026.

\bibitem{compatible}
B.-K. Ruan, T.-F. Hsiao, L.~Lo, and H.-H. Shuai, ``Is the future compatible?
  {D}iagnosing dynamic consistency in world action models,'' \emph{arXiv
  preprint arXiv:2605.07514}, 2026.

\bibitem{safecast}
H.~Rajaprakash, A.~Prajapati, R.~Xue, A.~Anwar, and J.~Thomason, ``{SAFECAST}:
  Robust failure detection for {VLA} policies with contrast-set training and
  calibration,'' \emph{arXiv preprint arXiv:2608.04246}, 2026.

\bibitem{sentinel}
C.~Agia, R.~Sinha, J.~Yang, Z.-a. Cao, R.~Antonova, M.~Pavone, and J.~Bohg,
  ``Unpacking failure modes of generative policies: Runtime monitoring of
  consistency and progress,'' in \emph{Conference on Robot Learning}, 2024.

\bibitem{farm}
H.~Pei, M.~Luo, S.~Wang, H.~Lv, J.~Guo, S.~Zhong, and R.~Ci, ``{FARM}: Reading
  failure signals from the internal predictive states of a frozen robotic world
  model,'' \emph{arXiv preprint arXiv:2609.11445}, 2026.

\bibitem{foresight}
H.~Zhang, Y.~Lu, B.~Wang, X.~Kang, Y.-L. Kuo, Z.~Cheng, M.~Wang, and O.~C.
  Jenkins, ``Foresight: Failure detection for long-horizon robotic manipulation
  with action-conditioned world model latents,'' \emph{arXiv preprint
  arXiv:2606.23085}, 2026.

\bibitem{jil}
W.~Li, Y.~Han, X.~Su, D.~Wu, K.~Huang, S.~You, F.~Wang, and C.~Xu,
  ``Calibrating world action models: From adaptive system 2 takeover to
  self-evolution,'' \emph{arXiv preprint arXiv:2611.30188}, 2026.

\bibitem{care}
R.~Liu, T.~Zheng, J.~Gu, and Z.~Wang, ``{CARE}: Certifying acceleration for
  vision-language-action inference,'' \emph{arXiv preprint arXiv:2610.08917},
  2026.

\bibitem{diagnose}
Z.~Su, ``Diagnose before you distill: Few-step world-action models without
  training,'' \emph{arXiv preprint arXiv:2612.17052}, 2026.

\bibitem{bac}
K.~Ji, Y.~Meng, H.~Cui, Y.~Li, J.~Zhou, S.~Hua, L.~Chen, and Z.~Wang,
  ``Block-wise adaptive caching for accelerating diffusion policy,''
  \emph{arXiv preprint arXiv:2506.13456}, 2025.

\bibitem{c3ache}
W.~Zhao, L.~Nguyen, Z.~Lu, and Y.~Shang, ``{C$^3$ache}: Accelerating world
  action models with cross inference chunk cache,'' \emph{arXiv preprint
  arXiv:2606.08962}, 2026.

\end{thebibliography}

\appendices
\section{What Was Fixed When}
\label{app:timeline}
\begin{table}[h]
\centering\scriptsize
\begin{tabular}{@{}p{.20\columnwidth}p{.74\columnwidth}@{}}
\toprule
Date (2026) & Event\\
\midrule
Dec 17--21 & Exploration runs. Signals, average, drift check, and thresholds chosen here.\\
Dec 21, 07:30 & Settings, starting states, and hypotheses of the confirmation runs fixed.\\
Dec 21, 09:13 & \method{} frozen.\\
Dec 22, 00:16 & Early look at the confirmation runs: original policy and 128 px only, with the first readout.\\
Dec 22, 16:00 & Problem with finished episodes found. Evaluation on running episodes added; scale, probe, and alarm levels refitted on running exploration episodes.\\
Dec 22, 17:15 & Rule ``better than every single signal'' fixed, before any confirmation result in this form.\\
Dec 22, 17:21 & Comparison at 10\% false alarms and predictions on the mechanism fixed, likewise.\\
Dec 22, 17:42 & Secondary evaluation on all 200 confirmation episodes fixed, likewise.\\
Dec 22, 20:00 & Early look at 100 confirmation episodes reserved for the drift check, five settings. The 100 evaluation episodes of the main analysis were not read.\\
Dec 23, morning & Confirmation runs complete; original, main, and secondary analysis run once, in this order.\\
\bottomrule
\end{tabular}
\end{table}

\noindent The evaluation on running episodes was thus added \emph{after} the original registration. The secondary analysis includes the 100 episodes of the early look, so it is not a second independent test.

\textbf{The original analysis} reads finished episodes at their last query and compares \method{} with value rise only. Its outcome:
\begin{itemize}
\item \textbf{Held:} \method{} has a higher AUROC than value rise ($+0.058$ $[+0.011, +0.115]$); the value and value rise keep their false-alarm rate in all five changed settings; the probe drifts with 128 px and 48 px images; one-step inference silences a sample-disagreement monitor.
\item \textbf{Did not hold:} \method{}'s own false-alarm rate rose by 13.5 points with 128 px images, and was not shown to stay within 10 points for one step and caching; \method{} caught more failures than value rise in all six settings, but with more than 5 points more false alarms in some; the drift check missed 6 of 14 changed cells; repair helped in 7 of 9 flagged cells, not in all; success with 128 px images was not unchanged ($-11.0$ points).
\end{itemize}

\textbf{Mechanism predictions.} Of 12 predictions fixed in advance, \nPredHeld{} held in the main analysis: independence of the signals (4 of 4) and imagined change being better at drops and collisions for the efficient methods.

\section{All 200 Starting States}
\begin{table*}[t]
\centering\small
\caption{\textbf{Secondary analysis,} all 200 confirmation starting states per setting.}
\label{tab:all}
\begin{tabular}{@{}l@{\hspace{6pt}}r@{\hspace{8pt}}ccccc@{\hspace{10pt}}ccccc@{}}
\toprule
& & \multicolumn{5}{c}{\textbf{AUROC}} & \multicolumn{5}{c@{}}{\textbf{Failures caught at 10\% false alarms (\%)}}\\
\cmidrule(r{10pt}){3-7}\cmidrule{8-12}
Setting & succ./fail. & Value & Rise & Imag. & Probe & \textbf{Guard} & Value & Rise & Imag. & Probe & \textbf{Guard}\\
\midrule
Original (5 steps) & 63/78 & 0.752 & 0.793 & 0.676 & 0.737 & \textbf{0.858} & 41 & 49 & 31 & 41 & \textbf{73}\\
Original, new noise & 61/84 & 0.765 & 0.787 & 0.689 & 0.704 & \textbf{0.854} & 39 & 45 & 32 & 17 & \textbf{70}\\
1 step & 57/89 & 0.691 & 0.724 & 0.686 & 0.681 & \textbf{0.801} & 27 & 35 & 34 & 6 & \textbf{52}\\
Caching & 60/94 & 0.711 & 0.749 & 0.701 & 0.699 & \textbf{0.835} & 30 & 38 & 32 & 20 & \textbf{63}\\
5-bit weights & 61/102 & 0.690 & 0.724 & 0.663 & 0.707 & \textbf{0.817} & 42 & 44 & 24 & 30 & \textbf{55}\\
128 px input & 54/100 & 0.667 & 0.687 & 0.717 & 0.690 & \textbf{0.797} & 31 & 32 & 31 & 25 & \textbf{50}\\
48 px input & 70/101 & 0.692 & 0.718 & 0.759 & 0.727 & \textbf{0.827} & 34 & 41 & 50 & 34 & \textbf{63}\\
\midrule
\textit{Average} & & 0.710 & 0.740 & 0.699 & 0.706 & \textbf{0.827} & 35 & 41 & 33 & 25 & \textbf{61}\\
\bottomrule
\end{tabular}
\end{table*}
Table~\ref{tab:all} repeats Table~\ref{tab:main} with twice as many episodes.

\section{Exploration Runs}
\label{app:explore}
\begin{table*}[t]
\centering\small
\caption{\textbf{Exploration runs,} on which the method was designed. These numbers are optimistic.}
\label{tab:explore}
\begin{tabular}{@{}l@{\hspace{6pt}}r@{\hspace{8pt}}ccccc@{\hspace{10pt}}ccccc@{}}
\toprule
& & \multicolumn{5}{c}{\textbf{AUROC}} & \multicolumn{5}{c@{}}{\textbf{Failures caught at 10\% false alarms (\%)}}\\
\cmidrule(r{10pt}){3-7}\cmidrule{8-12}
Setting & succ./fail. & Value & Rise & Imag. & Probe & \textbf{Guard} & Value & Rise & Imag. & Probe & \textbf{Guard}\\
\midrule
Original (5 steps) & 74/70 & 0.756 & 0.784 & 0.811 & 0.762 & \textbf{0.915} & 34 & 40 & 56 & 53 & \textbf{76}\\
1 step & 65/79 & 0.721 & 0.740 & 0.768 & 0.732 & \textbf{0.859} & 33 & 38 & 52 & 41 & \textbf{70}\\
3 steps & 67/75 & 0.681 & 0.702 & 0.791 & 0.758 & \textbf{0.858} & 29 & 35 & 57 & 48 & \textbf{68}\\
Caching & 76/75 & 0.669 & 0.703 & 0.752 & 0.762 & \textbf{0.838} & 29 & 36 & 44 & \textbf{60} & \textbf{60}\\
5-bit weights & 71/88 & 0.692 & 0.722 & 0.707 & 0.784 & \textbf{0.835} & 35 & 41 & 43 & 53 & \textbf{69}\\
128 px input & 65/76 & 0.731 & 0.755 & 0.717 & 0.782 & \textbf{0.852} & 36 & 39 & 45 & 49 & \textbf{71}\\
48 px input & 63/100 & 0.707 & 0.741 & 0.782 & 0.803 & \textbf{0.875} & 35 & 44 & 58 & 50 & \textbf{68}\\
\midrule
\textit{Average} & & 0.708 & 0.735 & 0.761 & 0.769 & \textbf{0.862} & 33 & 39 & 51 & 51 & \textbf{69}\\
\bottomrule
\end{tabular}
\end{table*}
Table~\ref{tab:explore} gives the results of the runs on which \method{} was designed: 300 episodes per setting, 100 for calibration and 200 for evaluation.

\section{Details for Reproduction}
\label{app:details}
\begin{itemize}
\item \textbf{Policy.} Cosmos-Policy-LIBERO-Predict2-2B, actions, future view, and value generated together; NVIDIA RTX 4080 Laptop GPU (12\,GB).
\item \textbf{Imagined change.} Root-mean-square difference between the imagined next and the current wrist-camera view in the model's latent space, averaged over queries $1$ to \nTq{}.
\item \textbf{Probe.} Mean features of transformer block 14, averaged over queries $1$ to \nTq{}, 16 principal components, logistic regression with $\ell_2$ penalty.
\item \textbf{Calibration.} 100 episodes of the original policy; \nFitS{} successes and \nFitF{} failures were still running at query \nTq{}.
\item \textbf{Probe realignment.} Linear map fitted to the 5th to 50th percentiles of unlabeled scores.
\item \textbf{Caching.} 21 of 28 transformer blocks reuse their output from the previous denoising step on steps 2 and 4.
\item \textbf{5-bit weights.} Symmetric rounding per output channel of every weight matrix in the transformer, then converted back.
\end{itemize}
\end{document}